\documentclass[aip,cha,reprint,amsmath,amssymb,superscriptaddress]{revtex4-2}
\usepackage{graphicx}
\usepackage{amsthm}
\usepackage{bm}
\usepackage{booktabs}
\usepackage[colorlinks=true,allcolors=blue]{hyperref}

\newtheorem{proposition}{Proposition}
\newtheorem{corollary}{Corollary}
\theoremstyle{remark}

\newcommand{\R}{\mathbb{R}}
\newcommand{\T}{^{\top}}
\newcommand{\Win}{W_{\mathrm{in}}}
\newcommand{\Wout}{W_{\mathrm{out}}}
\newcommand{\tz}{\tilde z}
\newcommand{\tU}{\tilde U}
\newcommand{\tV}{\tilde V}
\DeclareMathOperator{\rank}{rank}
\DeclareMathOperator{\col}{col}
\DeclareMathOperator{\diag}{diag}

\begin{document}

\title{Rank as a memory dial: structure and limits of low-rank echo state networks}

\author{Jongha Jeon}
\email[Author to whom correspondence should be addressed: ]{jongha.jeon@hanafn.com}
\affiliation{Hana Institute of Technology, Hana TI, 127 Teheran-ro, Gangnam-gu, Seoul, Republic of Korea}
\author{Jinhyung Kim}
\email{jacklynkim@hanafn.com}
\affiliation{Hana Institute of Technology, Hana TI, 127 Teheran-ro, Gangnam-gu, Seoul, Republic of Korea}

\date{16 December 2026}

\begin{abstract}
In this paper, we study echo state networks whose recurrent matrix $W=UV\T$ is a fixed random matrix of rank $r$ much smaller than the number of neurons $N$, with only the linear readout trained.
As is known for low-rank recurrent networks, the $r$-dimensional latent state $z=V\T x$ obeys a closed recursion, and we work out what this implies for reservoir computing.
It turns out that the echo state property of the reservoir is equivalent to that of the latent recursion, and that, for every trajectory, $N-r$ conditional Lyapunov exponents equal $\log(1-a)$, where $a$ is the leak rate, while the remaining ones are those of the latent recursion.
In closed loop, the network is an autonomous map of dimension at most $r+d$, where $d$ is the output dimension. Consequently, the delay reconstruction of any signal it generates has dimension at most $r+d$, independently of $N$.
The linear memory capacity is at most $r+d_{\mathrm{in}}$, and for scalar input it equals $r+1$ almost surely.
In a benchmark on 8 tasks, with hyperparameters selected on validation data and the test error measured over 30 random seeds, the one-step error of low rank is significantly lower than that of at least one full-rank reservoir on 2 tasks, significantly higher on 3, and indistinguishable on the rest.
These 2 tasks need no memory, and on them a network without recurrence performs as well or better.
On the tasks on which low rank is worse, the network without recurrence has a higher one-step error than the recurrent models.
With scalar observation of the Lorenz and R\"ossler flows, networks in closed loop below the lower bound on the rank collapse to fixed points or periodic orbits.
On the 2 memory tasks, a nonlinear vector autoregression on delayed inputs, which has no recurrence, has a lower one-step error than every reservoir we tested.
This suggests that the rank acts as a control of memory, not as a general improvement.
\end{abstract}

\maketitle

\begin{quotation}
Reservoir computers predict chaotic signals with a large random recurrent network whose output weights alone are trained.
Several recent studies, however, report that the recurrent connections matter little when the full state of the system is observed.
In this work, we examine networks whose recurrent matrix has low rank $r$, a family that ranges from no recurrence ($r=0$) to a full-rank recurrent matrix ($r=N$).
For this family, the recurrent dynamics can be written exactly in a small number of latent variables. This gives simple statements about stability, Lyapunov exponents, memory, and the dimension of the signals that the trained network can generate.
A benchmark on 8 tasks, with hyperparameters selected on validation data, then shows on which tasks low rank is better or worse than full-rank reservoirs, and suggests why.
We believe that the rank provides a simple way to control the memory of a reservoir and to understand what its recurrent connections contribute.
\end{quotation}

\section{Introduction}

In an echo state network (ESN), a fixed random recurrent network is driven by the input, and only a linear readout of its state is fitted.\cite{jaeger2001echo,maass2002real,lukosevicius2009reservoir}
With the output fed back as input, the trained network becomes an autonomous system that can reproduce the short-term evolution and the long-term statistics of chaotic systems.\cite{pathak2018model,lu2018attractor}
The recurrent matrix $W$ is usually a sparse or dense random matrix of full rank, and its scale is tuned through the spectral radius.

In this paper, we consider reservoirs with $W=UV\T$ of rank $r\ll N$, where $U$ and $V$ are fixed random $N\times r$ matrices.
Low-rank connectivity has been studied extensively in theoretical neuroscience, where it is usually trained or designed.\cite{mastrogiuseppe2018linking,schuessler2020dynamics,beiran2021shaping,dubreuil2022role}
It is known in that field that a network of rank $r$ can be reduced to an $r$-dimensional dynamical system for any network size.\cite{beiran2021shaping,valente2022extracting,valente2022probing,pals2024inferring}
In reservoir computing, low-rank terms have been used as additions to a standard random reservoir, either adapted online\cite{wan2026lora} or as learned feedback.\cite{hakim2026theory}
However, to the best of our knowledge, a reservoir whose recurrent matrix is purely low rank, fixed and random has not been studied.

This work makes two contributions.
First, we apply the known reduction to the leaky discrete-time ESN and derive its consequences for quantities used in reservoir computing (Sec.~\ref{sec:theory}).
We show that the echo state property of the reservoir is equivalent to that of the latent recursion (Corollary~\ref{cor:esp}), and we obtain the conditional Lyapunov spectrum and a Kaplan--Yorke bound (Proposition~\ref{prop:lyap} and Corollary~\ref{cor:ky}).
For the closed loop, we bound the dimension of the system and of the signals it generates (Proposition~\ref{prop:closed} and Corollary~\ref{cor:dim}), and for linear echo state networks we give the memory capacity (Proposition~\ref{prop:mc}).
Gonon, Grigoryeva and Ortega proved that the linear memory capacity equals the rank of the Kalman controllability matrix.\cite{gonon2020memory,ballarin2024memory}
Proposition~\ref{prop:mc} extends this theorem to low-rank reservoirs, whose state matrix is singular when $a=1$.
We give complete proofs because the hypotheses, such as a readout that is affine in the state in Proposition~\ref{prop:closed}, matter in the applications.

Second, we compare low-rank reservoirs with sparse, dense and orthogonal full-rank reservoirs on 8 tasks (Secs.~\ref{sec:protocol}--\ref{sec:why}).
Hyperparameters are selected on a validation set with 5 random seeds, and the performance is measured on a test set with 30 other random seeds.
The outcome is mixed, and a control without recurrence suggests an explanation of its pattern.
Low rank is better on 2 fully observed systems, for which it has been reported that recurrence is not needed,\cite{griffith2019forecasting,pyle2021domain,storm2022constraints,parlitz2024learning} and worse on the 2 tasks that require memory and, slightly, on the Lorenz system.
Further experiments test this interpretation under partial observation and against delay-based models.\cite{gauthier2021next,bollt2021explaining}

This paper is organised as follows.
Section~\ref{sec:model} introduces the model.
In Sec.~\ref{sec:theory}, we derive the properties of low-rank reservoirs and confirm them numerically.
Section~\ref{sec:protocol} describes the numerical experiments, and Sec.~\ref{sec:results} reports their results.
In Sec.~\ref{sec:why}, we discuss why low rank is better on some tasks and worse on others, and Sec.~\ref{sec:discussion} concludes the paper.

\section{Low-rank echo state networks}
\label{sec:model}

The reservoir state $x_t\in\R^N$ evolves as
\begin{equation}
x_{t+1}=(1-a)\,x_t+a\,f\!\left(Wx_t+c_t\right),\qquad c_t=w_0+\Win u_t,
\label{eq:esn}
\end{equation}
with leak rate $a\in(0,1]$, input $u_t\in\R^{d_{\mathrm{in}}}$, bias $w_0\in\R^N$, input matrix $\Win\in\R^{N\times d_{\mathrm{in}}}$ and $f$ applied componentwise.\cite{jaeger2007optimization}
We assume that $f$ is $C^1$ with $0\le f'\le 1$; in the experiments, $f=\tanh$.
The output is $\hat y_t=\Wout\T x_t+b\in\R^{d}$, with $\Wout$ and $b$ fitted by ridge regression.
For a low-rank reservoir, the recurrent matrix is
\begin{equation}
W=UV\T,\qquad U,V\in\R^{N\times r},\qquad \rank V=r .
\end{equation}
Any scale factor, such as the spectral radius of $W$, is absorbed into $U$.
We call $z_t=V\T x_t\in\R^r$ the latent state.

\section{Theoretical results}
\label{sec:theory}

\subsection{Reduction to the latent state}

\begin{proposition}[Latent recursion]
\label{prop:red}
For every solution of Eq.~\eqref{eq:esn} with $W=UV\T$,
\begin{align}
z_{t+1}&=(1-a)\,z_t+a\,V\T f(Uz_t+c_t), \label{eq:latent}\\
x_{t+1}&=(1-a)\,x_t+a\,f(Uz_t+c_t). \label{eq:slave}
\end{align}
Since $V\T$ is onto, every $z_0\in\R^r$ is the latent state of some $x_0$.
\end{proposition}
\begin{proof}
Insert $V\T x_t=z_t$ into Eq.~\eqref{eq:esn} to get Eq.~\eqref{eq:slave}, and multiply by $V\T$ to get Eq.~\eqref{eq:latent}.
\end{proof}

Equation~\eqref{eq:latent} is the discrete-time ESN form of the collective-variable equations of low-rank networks, which hold for any finite size,\cite{beiran2021shaping,valente2022extracting} and an Euler discretisation of those equations has the same form.\cite{pals2024inferring}
There is, however, one difference.
In the rate models of that literature, the nonlinearity acts before the connectivity, so the state converges to the linear subspace spanned by the columns of $U$ and the input directions.
In Eq.~\eqref{eq:esn}, the nonlinearity acts after the connectivity, and $x_t$ is not confined; in fact, in our simulations the matrix of states collected over the $3000$ training steps has numerical rank $N$ for $r\ge 20$ and $N=500$, with singular values counted above the threshold $\sigma_{\max}\,T\,\epsilon$, where $T=3000$ and $\epsilon$ is the machine precision.
Only the recurrent loop is low dimensional.
By Eq.~\eqref{eq:slave}, $x_t$ is a leaky average of the random features $f(Uz+c)$ of the latent state and the input.
For $a=1$, the reservoir is thus an $r$-dimensional driven system followed by a random feature layer of width $N$.

We have confirmed Proposition~\ref{prop:red} numerically, using the code of the benchmark as for all numerical results in this section. For $N=300$, $r\in\{2,5,20\}$ and 5 random seeds, the latent recursion and $V\T x_t$ agree to a relative error of $1.5\times10^{-13}$ over $1000$ steps.

\begin{corollary}[Echo state property]
\label{cor:esp}
Fix an input sequence. The differences $x_t-x'_t$ of any two solutions of Eq.~\eqref{eq:esn} tend to zero for all initial conditions if and only if the differences $z_t-z'_t$ of any two solutions of Eq.~\eqref{eq:latent} do. The same holds with convergence uniform over bounded sets of initial conditions.
\end{corollary}
\begin{proof}
Let $e_t=x_t-x'_t$ and $\zeta_t=V\T e_t$.
If $e_t\to0$ for all pairs, then, since every pair of latent initial conditions lifts to a pair of states, $\|\zeta_t\|\le\|V\|\|e_t\|\to0$.
Conversely, Eq.~\eqref{eq:slave} and the fact that $f$ is $1$-Lipschitz in each component give, in the Euclidean norm, $\|e_{t+1}\|\le(1-a)\|e_t\|+a\|U\|\|\zeta_t\|$, hence
$\|e_t\|\le(1-a)^t\|e_0\|+a\|U\|\sum_{k<t}(1-a)^{t-1-k}\|\zeta_k\|$,
which tends to zero when $\zeta_t\to0$ (for $a=1$, $\|e_{t+1}\|\le\|U\|\|\zeta_t\|$).
Uniformity is inherited in both directions.
\end{proof}

By the mean value theorem applied to each component, $\zeta_{t+1}=[(1-a)I_r+aV\T\tilde D_tU]\zeta_t$ for a diagonal matrix $\tilde D_t$ with entries in $[0,1]$.
A sufficient condition for the echo state property is thus $\sup_D\|(1-a)I_r+aV\T DU\|<1$ in some norm on $\R^r$, where the supremum is taken over all diagonal matrices $D$ with entries in $[0,1]$.
If $\rank U=r$, then in the norm $\|\zeta\|_U=\|U\zeta\|$ the left-hand side is at most $(1-a)+a\,\sigma_{\max}(W)$, so this condition is never more restrictive than the classical one $\sigma_{\max}(W)<1$.\cite{jaeger2001echo}

\subsection{Lyapunov spectrum}
\label{sec:lyap}

Along a trajectory, the Jacobian of Eq.~\eqref{eq:esn} is $M_t=(1-a)I+aD_tUV\T$ with $D_t=\diag f'(Uz_t+c_t)$, and that of Eq.~\eqref{eq:latent} is $A_t=(1-a)I_r+aV\T D_tU$.
Let $\Phi_t=M_{t-1}\cdots M_0$ and $\Psi_t=A_{t-1}\cdots A_0$.
For a matrix product $\Phi$, we write $\lambda_\Phi(\delta)=\limsup_{t}t^{-1}\log\|\Phi_t\delta\|$ for the characteristic exponent of a vector $\delta$; the exponents of $\Phi$ and their multiplicities are defined by the dimensions of the subspaces $\{\delta:\lambda_\Phi(\delta)\le\lambda\}$.
Since the input is external, these are conditional Lyapunov exponents.
Let $\kappa=-\log(1-a)\in(0,\infty]$.

\begin{proposition}[Spectrum]
\label{prop:lyap}
(i) $K=\ker V\T$ is invariant under every $M_t$, with $M_t|_K=(1-a)I$, and $V\T M_t=A_tV\T$.
(ii) For every trajectory and every $a\in(0,1]$, the characteristic exponents of $\Phi$, with multiplicity, are those of $\Psi$ together with $-\kappa$ repeated $N-r$ times.
(iii) $\det\Phi_t=(1-a)^{t(N-r)}\det\Psi_t$; hence, for $a<1$ and when $\det\Psi_t\neq0$, $\Phi$ is Lyapunov regular if and only if $\Psi$ is.
\end{proposition}

Part (i) is a direct computation.
The proof of (ii) is given in Appendix~\ref{app:lyap}.
It uses only that the restriction to $K$ is exactly a multiple of the identity and that $\|D_tU\|\le\|U\|$, and it needs neither invertibility nor an invariant measure.
For a general block-triangular product, the corresponding statement requires regularity.\cite{arnold1998random,aoun2020random}
The same observation was made recently, in the stationary ergodic case, for products of scalar multiples of the identity plus a low-rank term with a fixed row space.\cite{rastegar2026lyapunov}
Under regularity, which holds almost everywhere with respect to an ergodic invariant measure,\cite{oseledets1968multiplicative} these exponents are the ones computed by the standard QR method.

\begin{figure}
\includegraphics[width=\columnwidth]{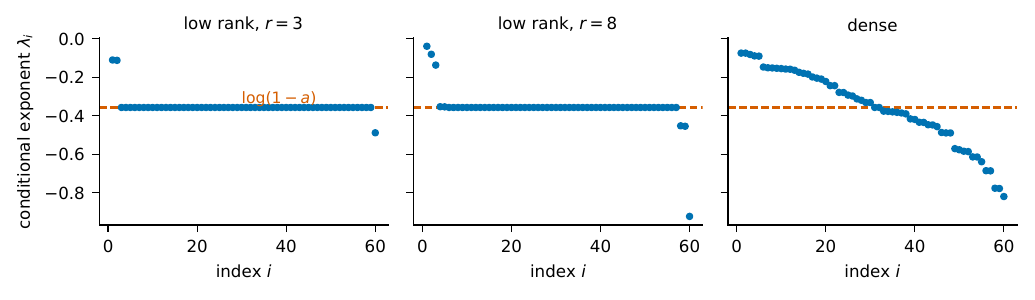}
\caption{Conditional Lyapunov spectrum of a driven reservoir with $N=60$ and $a=0.3$. For rank $r$, $N-r$ exponents coincide with $\log(1-a)$ (dashed), as stated in Proposition~\ref{prop:lyap}.}
\label{fig:lyap}
\end{figure}

Figure~\ref{fig:lyap} illustrates Proposition~\ref{prop:lyap}. For $N=60$ and $a=0.3$, the spectrum computed over $4000$ steps has a plateau of $N-r$ values, which agree with $\log(1-a)=-0.35667$ to about $10^{-5}$, and the latent exponents fall on both sides of it. A dense reservoir shows no such plateau.

\begin{corollary}[Kaplan--Yorke bound]
\label{cor:ky}
At most $r$ exponents exceed $-\kappa$. Let $S_+$ be the sum of the positive exponents of $\Psi$. Then the Kaplan--Yorke dimension\cite{kaplan1979chaotic,frederickson1983liapunov} satisfies $D_{\mathrm{KY}}\le r+S_+/\kappa$, and $D_{\mathrm{KY}}\le r$ for $a=1$.
\end{corollary}
\begin{proof}
Let $S(s)$ be the piecewise linear interpolation of the partial sums of the ordered spectrum, so that $D_{\mathrm{KY}}=\sup\{s:S(s)\ge0\}$.
$S(s)$ is the maximum of $\sum_iw_i\lambda_i$ over weights $w_i\in[0,1]$ with $\sum_iw_i=s$.
For $s\ge r$, the latent exponents contribute at most $S_+$ and the weights on the exponents $-\kappa$ sum to at least $s-r$, so $S(s)\le S_+-\kappa(s-r)$, which is negative for $s>r+S_+/\kappa$.
\end{proof}

For $a<1$, the Kaplan--Yorke dimension can exceed $r$.
This is because the leaky average in Eq.~\eqref{eq:slave} is a linear filter of a chaotic signal, which can raise the Lyapunov dimension of the state.\cite{badii1988dimension}
It is shown in Ref.~\onlinecite{hart2024attractor} that faithful attractor reconstruction requires the largest conditional Lyapunov exponent of the reservoir to be significantly more negative than the most negative Lyapunov exponent of the target system. By Proposition~\ref{prop:lyap}, the largest conditional exponent of a low-rank reservoir is at least $\log(1-a)$. Hence, for $a<1$ and $r<N$, this condition can hold only if $\log(1-a)$ is below the most negative Lyapunov exponent of the target system per sampling interval; for $a=1$, the $N-r$ exponents equal $-\infty$ and impose no constraint.

\subsection{Closed-loop prediction}

In closed-loop prediction, the output is fed back as the next input, $u_t=\hat y_t$, with $d_{\mathrm{in}}=d$.
Feeding the output back adds the matrix $\Win\Wout\T$, of rank at most $d$, to the recurrent matrix,\cite{mastrogiuseppe2018linking,rivkind2017local} so that, with a low-rank $W$, the closed loop is again a low-rank network.

\begin{proposition}[Closed loop]
\label{prop:closed}
Let $u_t=\Wout\T x_t+b$. Then Eq.~\eqref{eq:esn} becomes $x_{t+1}=(1-a)x_t+af(\tU\tV\T x_t+\tilde c)$ with $\tU=[U,\Win]$, $\tV=[V,\Wout]$ and $\tilde c=w_0+\Win b$.
The variable $\tz_t=\tV\T x_t\in\R^{r+d}$ satisfies the autonomous recursion
\begin{equation}
\tz_{t+1}=G(\tz_t):=(1-a)\tz_t+a\tV\T f(\tU\tz_t+\tilde c),
\label{eq:closed}
\end{equation}
and $\hat y_t=P\tz_t+b$, where $P$ selects the last $d$ coordinates.
The sequence $\tz_t$ stays in the range of $\tV\T$, of dimension $\rho=\rank\tV\le r+d$.
\end{proposition}
\begin{proof}
$\Win u_t=\Win\Wout\T x_t+\Win b$, so the argument of $f$ is $(UV\T+\Win\Wout\T)x_t+\tilde c=\tU\tV\T x_t+\tilde c$. Multiply by $\tV\T$.
\end{proof}

Note that the statement requires a readout that is affine in the state; it does not hold for readouts that include squared state components or the input.
Proposition~\ref{prop:lyap} and Corollary~\ref{cor:ky} apply to the closed loop with $r$ replaced by $\rho$, so the network in closed loop has at most $r+d$ exponents different from $\log(1-a)$.
For a full-rank reservoir, the same construction gives no reduction in dimension.
We have also confirmed Proposition~\ref{prop:closed} numerically: for trained networks with $N=500$ in closed loop on 3 tasks, $\tV\T x_t$ and the recursion~\eqref{eq:closed} agree to a relative error below $2\times10^{-10}$ after $20$ steps; afterwards, the difference grows at the rate of the largest exponent, as expected for a chaotic orbit.

\begin{corollary}[Dimension of generated signals]
\label{cor:dim}
Let $f$ be bounded. For every orbit of the closed loop and every $m\ge1$, the $\omega$-limit set $A^{(m)}\subset\R^{md}$ of the delay vectors $(\hat y_t,\dots,\hat y_{t+m-1})$ is compact and has upper box dimension, hence Hausdorff dimension, at most $\rho\le r+d$, for every $N$, $a$ and $m$.
\end{corollary}
\begin{proof}
For bounded $f$, the state, and therefore $\tz_t$, is bounded, so its $\omega$-limit set $\Omega$ is a compact subset of a $\rho$-dimensional subspace and has upper box dimension at most $\rho$.
With $H_m(z)=(Pz+b,\dots,PG^{m-1}(z)+b)$, compactness and continuity give $A^{(m)}=H_m(\Omega)$.
$H_m$ is $C^1$, hence Lipschitz on the convex hull of $\Omega$, and Lipschitz maps do not increase the upper box dimension.
\end{proof}

Corollary~\ref{cor:dim} gives a lower bound on the rank.
Suppose that the network in closed loop reproduces a target signal exactly, in the sense that $A^{(m)}$ contains a bi-Lipschitz copy of the delay reconstruction of the target attractor, whose upper box dimension is $D$.
Then $r+d\ge D$, that is,
\begin{equation}
r\ \ge\ \lceil D-d\rceil .
\label{eq:need}
\end{equation}
With full observation, the condition is met by $r=0$.
For a scalar observation ($d=1$), using the Kaplan--Yorke dimensions $1.26$, $2.06$ and $2.01$ of the H\'enon, Lorenz and R\"ossler attractors\cite{sprott2001improved} as estimates of $D$, it requires $r\ge1$, $r\ge2$ and $r\ge2$, respectively.

This statement has three limitations.
First, it follows directly from Proposition~\ref{prop:closed}; what it adds is that the bound does not depend on $N$ or on the leak rate.
Second, it concerns exact reproduction. A periodic orbit can approximate a chaotic attractor to any finite precision, so the bound does not exclude accurate short-term prediction for smaller ranks.
Third, the condition is only necessary, and Sec.~\ref{sec:dimension} shows that it is not sufficient in our experiments. Embedding theorems for reservoirs\cite{hart2020embedding,grigoryeva2023learning} give sufficient conditions of the type ``state dimension larger than twice the attractor dimension'' for full-rank or linear state maps, but they do not apply here.
If a continuous map $F$ from the target attractor to $\R^{r+d}$ conjugates the target dynamics $\varphi$ to $G$ and reproduces the observable $h$, in the sense that $\hat y_t=h(\varphi(p))$ whenever $\tz_t=F(p)$, then $H_m\circ F$ is the delay map composed with $\varphi$, so $F$ is injective whenever the delay map is,\cite{sauer1991embedology} and the attractor must embed topologically in $\R^{r+d}$.
A generic map of a set of dimension $D$ into $\R^{n}$ has self-intersections of dimension about $2D-n$, which suggests that faithful reproduction needs $r+d>2D$.
This is a heuristic, and we test it numerically in Sec.~\ref{sec:dimension}.

\subsection{Memory capacity}
\label{sec:mc}

The memory capacity is $\mathrm{MC}=\sum_{k\ge0}\sum_{j\le d_{\mathrm{in}}}R^2_{k,j}$, where $R^2_{k,j}$ is the squared multiple correlation between the $j$th component of $u_{t-k}$ and the state $x_{t+1}$, the first state that depends on $u_t$.\cite{jaeger2002short}

\begin{proposition}[Linear memory capacity]
\label{prop:mc}
Let $f$ be the identity, let the spectral radius of $A=(1-a)I+aUV\T$ be less than one, and let $u_t$ be i.i.d.\ in time with uncorrelated components of finite non-zero variance.
Let $\mathcal K$ be the column space of the controllability matrix $[\Win,A\Win,\dots,A^{N-1}\Win]$.
In the stationary regime,
\begin{equation}
\mathrm{MC}=\dim\mathcal K\le\dim\!\big(\col\Win+\col U\big)\le r+d_{\mathrm{in}}.
\end{equation}
If $d_{\mathrm{in}}=1$, $r<N$ and $(U,V,\Win)$ has a joint density, then $\mathrm{MC}=r+1$ almost surely.
\end{proposition}
\begin{proof}
The centred stationary state is $x_{t+1}-\bar x=a\sum_{k\ge0}A^k\Win(u_{t-k}-\bar u)$. Its covariance is $a^2\sum_{k}A^k\Win\Sigma_u\Win\T(A\T)^k$ with $\Sigma_u$ diagonal and positive, so its range is $\mathcal K$.
Let $q=\dim\mathcal K$ and let $e_1,\dots,e_q$ be the components of the whitened state. They are orthonormal in $L^2$ and lie in the closed span of the normalised delayed inputs $\tilde u_{k,j}$, which form an orthonormal family.
Since $R^2_{k,j}=\sum_i\langle e_i,\tilde u_{k,j}\rangle^2$, Parseval's identity gives $\mathrm{MC}=\sum_i\|e_i\|^2=q$.
Because $A$ differs from $aUV\T$ by a multiple of the identity, $\mathcal K$ is also the Krylov space of $UV\T$, which maps $\R^N$ into $\col U$; hence $\mathcal K\subseteq\col\Win+\col U$.
For $d_{\mathrm{in}}=1$, write $w=\Win$, $M=V\T U$ and $b=V\T w$. Then $(UV\T)^kw=UM^{k-1}b$ for $k\ge1$, so $q=1+\rank[b,Mb,\dots,M^{r-1}b]$ whenever $\rank U=r$ and $w\notin\col U$.
The determinant of $[b,Mb,\dots,M^{r-1}b]$ is a polynomial in the entries of $U$, $V$ and $w$. It is not identically zero: take $V=Q$ with orthonormal columns, $U=QC$ with $C$ the cyclic shift and $w=Qe_1+w_\perp$ with $0\ne w_\perp\perp\col Q$.
Its zero set, the set where $\rank U<r$ and the set where $w\in\col U$ therefore have measure zero.
\end{proof}

Gonon, Grigoryeva and Ortega proved that the memory capacity of a linear system driven by white noise equals the rank of its Kalman controllability matrix when the state matrix has spectral norm less than one and its restriction to the controllable subspace is diagonalisable with non-zero eigenvalues.\cite{gonon2020memory,ballarin2024memory}
For $a=1$ and $\dim\mathcal K=r+1$, however, that restriction is singular, because $A$ maps $\mathcal K$ into the $r$-dimensional space $\col U$.
For this reason, we give a proof based on Parseval's identity that needs neither diagonalisability nor non-zero eigenvalues.
Specific to low rank are the inclusion $\mathcal K\subseteq\col\Win+\col U$ and the almost-sure value $r+1$.
Linear echo state networks with generic full-rank weights have $\mathrm{MC}=N$,\cite{gonon2020memory,ballarin2024memory} so low rank reduces the linear memory capacity itself from $N$ to $r+1$, and not only its upper bound.

Simulation-based estimates of the memory capacity fall below these exact values once the state covariance becomes ill-conditioned.
Ballarin, Grigoryeva and Ortega showed that this gap is numerical: it comes from the conditioning of the Krylov matrix, and they give methods that recover the exact value.\cite{ballarin2024memory}
For linear echo state networks, we therefore compare reservoirs by their exact capacity and use estimates only where they can be compared with it.

\begin{figure*}
\includegraphics[width=0.8\textwidth]{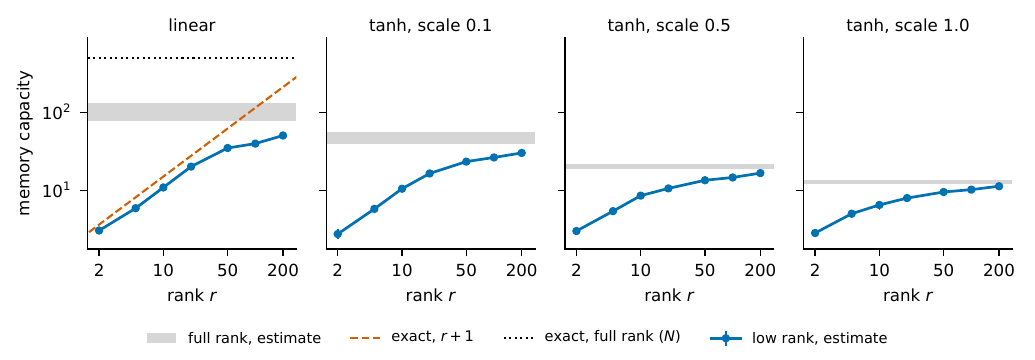}
\caption{Memory capacity against rank for $N=500$ and $a=1$. The estimates are the mean and standard deviation over 3 random seeds, with lags $0$--$400$. Grey band: range of the estimates for sparse, dense and orthogonal full-rank reservoirs. Linear panel: exact value $r+1$ of Proposition~\ref{prop:mc} (dashed) and exact value $N$ of the full-rank reservoirs (dotted); estimates below them are numerical artefacts.\cite{ballarin2024memory} The $\tanh$ panels use input scales $0.1$, $0.5$ and $1.0$.}
\label{fig:mc}
\end{figure*}

In order to verify Proposition~\ref{prop:mc} numerically, we use linear echo state networks with $N=500$, $a=1$ and 3 random seeds. The dimension of the Krylov space, computed by Arnoldi iteration with reorthogonalisation, is $r+1$ for every rank tested and $500$ for the sparse, dense and orthogonal reservoirs, for every breakdown tolerance between $10^{-6}$ and $10^{-12}$. In exact rational arithmetic, the rank of the controllability matrix is $r+1$ in all $15$ random cases with $N\le15$, including $a<1$ and $r=N-1$.
For the simulation-based estimate, the readout is fitted on $60\%$ of $8500$ steps and the squared correlations are computed on the rest, with lags $0$--$400$ and a pseudo-inverse cutoff of $10^{-12}$ relative to the largest eigenvalue. The estimate is $3.09$, $5.97$, $10.98$ and $20.3$ for $r=2,5,10,20$ (Fig.~\ref{fig:mc}). At $r=2$ it exceeds the exact value, as finite-sample estimates of the capacity are biased upward,\cite{ballarin2024memory} and at $r=20$ it is slightly below it.
For $r\ge50$ and for the full-rank reservoirs, however, it is far below the exact value ($51$ against $201$ at $r=200$; $77$--$130$ against $500$).
The sample state covariance has only $64$ ($r=200$) and $170$ (orthogonal) eigenvalues above machine precision relative to the largest one, and lowering the cutoff to $10^{-16}$ raises the estimates only to $62$ and $168$ (random seed $0$).
This is the numerical gap described by Ballarin, Grigoryeva and Ortega,\cite{ballarin2024memory} and the full-rank estimates in Fig.~\ref{fig:mc} do not measure the memory of those networks.

For $f=\tanh$, the total information processing capacity is bounded by the number of linearly independent state variables,\cite{dambre2012information} which is at most $N$ for both low-rank and full-rank reservoirs.
Note that the linear memory capacity of a nonlinear network is not a property of the network alone.
Ballarin, Grigoryeva and Ortega proved this for activations that are linear on a neighbourhood of zero and constant beyond a threshold, with i.i.d.\ Rademacher inputs, a state matrix of spectral norm less than one and an input matrix without zero entries: the capacity is $1$ when the input scale is large enough and equals that of the corresponding linear network when it is small enough.\cite{ballarin2025nonlinear}
Together with Proposition~\ref{prop:mc}, the second regime gives $\mathrm{MC}=r+1$ almost surely for a low-rank network of this kind with $d_{\mathrm{in}}=1$, $a=1$, $w_0=0$ and $\|UV\T\|_2<1$.
The $\tanh$ function is not of this kind, and our values for reservoirs with the $\tanh$ activation are comparisons at a fixed input distribution, here uniform inputs at $3$ scales, rather than intrinsic memory.
Whether low rank changes the total capacity or only moves it from linear memory to nonlinear functions of the latent state is not addressed by these estimates.
For reservoirs with the $\tanh$ activation, the estimate increases with $r$ and stays below that of the full-rank reservoirs at every rank and at each of the three input scales. For $r\ge5$ and for the full-rank reservoirs, it decreases as the input scale grows, while at $r=2$ it lies between $2.8$ and $3.1$ at all three scales.

\subsection{Computational cost}
\label{sec:cost}

One state update costs $O(N(r+d_{\mathrm{in}}))$ operations, compared with $O(N^2)$ for a dense reservoir and $O(Nk)$ for a sparse one with $k$ connections per neuron.
Training the readout with $T$ training steps costs $O(TN^2+N^3)$ regardless of the structure of $W$.
Low rank is therefore cheaper per update than a dense reservoir, and cheaper or more expensive than a sparse reservoir depending on whether $r+d_{\mathrm{in}}$ is smaller or larger than $k$; the cost of training the readout is the same in all cases (measured times are given in Appendix~\ref{app:details}).

\section{Numerical experiments}
\label{sec:protocol}

We use 6 prediction tasks on autonomous dynamical systems, scored on both one-step and closed-loop prediction: the logistic map (control parameter $3.9$), the H\'enon map\cite{henon1976two} ($x$ coordinate), and the full states of the Lorenz\cite{lorenz1963deterministic} (sampling interval $0.02$), R\"ossler\cite{rossler1976equation} ($0.1$) and Lorenz-96\cite{lorenz1996predictability} (8 variables, $F=8$, interval $0.05$) systems, and the Mackey--Glass delay equation\cite{mackey1977oscillation} ($\tau=17$, interval $1$).
In addition, we use the input-driven NARMA10 task\cite{atiya2000new} and a stochastic task, a two-regime Markov-switching AR(1) process, which is scored on one-step prediction only.
Each series has $200$ washout, $3000$ training, $1000$ validation and $2000$ test steps and is standardised with the mean and standard deviation of the training set.

We set $N=500$ and $f=\tanh$.
For low rank, $r\in\{2,5,10,20,50,100,200\}$ with independent standard normal $U$ and $V$, normalised so that $V\T U$, and hence $W$, has unit spectral radius, and then multiplied by a spectral radius from the hyperparameter grid below.
For the full-rank baselines, we use sparse (density $0.01$, $0.05$, $0.2$), dense Gaussian and random orthogonal reservoirs, normalised in the same way.
As a secondary control, we also use dense reservoirs of small size $N\in\{20,50,100\}$.
The entries of $\Win$ and $w_0$ are drawn independently and uniformly from $[-\gamma,\gamma]$, where $\gamma$ is the input scale.
The hyperparameter grid, common to all models, consists of the leak rate $a=0.3$, $0.6$ or $1$, the spectral radius $0.4$, $0.8$ or $1.2$, the input scale $\gamma=0.1$, $0.5$ or $1$, and the ridge parameter $10^{-10}$, $10^{-8}$, $10^{-6}$, $10^{-4}$ or $10^{-2}$.

One-step prediction is scored by the normalised root mean square error (NRMSE).
Closed-loop prediction is scored by the valid prediction time (VPT), that is, the number of closed-loop steps until the root mean square error of the standardised output first exceeds $0.4$, averaged over $10$ evenly spaced starting points in the test set and capped at $600$ steps.

For every task and every model (each rank, each sparsity level and each of the other reservoirs), the configuration with the best mean validation score over random seeds $0$--$4$ is selected, separately for the NRMSE and for the VPT.
Among the ranks and among the sparsity levels, the one with the best mean validation score is then selected in the same way, so that low-rank and sparse reservoirs are each represented by one model.
The selected configurations are then trained with random seeds $100$--$129$, which change both the data and the random matrices, and scored on the test set.
The test set is not used for any choice of hyperparameters or models.

Low rank is compared with each of the $3$ full-rank baselines by a two-sided Wilcoxon signed-rank test\cite{wilcoxon1945individual} paired by random seed, on the logarithm of the NRMSE ($24$ comparisons) and on the VPT ($18$ comparisons), with Holm correction\cite{holm1979simple} within each score.
We also examine, with the same tests, the hypothesis that low rank is worse than all $3$ full-rank baselines on NARMA10.

\section{Results}
\label{sec:results}

\begin{table}
\caption{One-step NRMSE on the test set (geometric mean over 30 random seeds). Ratio: low rank divided by baseline; values below one favour low rank. Bold: Holm-adjusted $p<0.05$ over the 24 comparisons.}
\label{tab:A}
\begin{ruledtabular}
\begin{tabular}{lrcccc}
Task & $r$ & Low rank & \multicolumn{3}{c}{Ratio to} \\
 & & & sparse & dense & orthogonal \\
\hline
Logistic & 5 & $1.76\times10^{-5}$ & \textbf{0.83} & \textbf{0.82} & \textbf{0.78} \\
H\'enon & 20 & $2.51\times10^{-5}$ & 1.03 & 0.99 & 0.97 \\
Lorenz & 200 & $1.25\times10^{-5}$ & \textbf{1.08} & 1.06 & \textbf{1.08} \\
R\"ossler & 5 & $1.85\times10^{-5}$ & 0.96 & 0.99 & 0.92 \\
Lorenz-96 & 20 & $3.88\times10^{-3}$ & 0.97 & \textbf{0.83} & \textbf{0.78} \\
Mackey--Glass & 200 & $1.06\times10^{-4}$ & \textbf{1.58} & \textbf{1.37} & \textbf{1.72} \\
NARMA10 & 200 & $0.189$ & 1.05 & \textbf{1.07} & 1.03 \\
Switching AR(1) & 100 & $0.646$ & 1.00 & 1.00 & 1.00 \\
\end{tabular}
\end{ruledtabular}
\end{table}

\begin{table}
\caption{Valid prediction time in steps on the test set (mean over 30 random seeds). Difference: low rank minus baseline. Bold: Holm-adjusted $p<0.05$ over the 18 comparisons.}
\label{tab:B}
\begin{ruledtabular}
\begin{tabular}{lrcccc}
Task & $r$ & Low rank & \multicolumn{3}{c}{Difference to} \\
 & & & sparse & dense & orthogonal \\
\hline
Logistic & 5 & 14.1 & $-0.4$ & $-0.4$ & $-0.1$ \\
H\'enon & 10 & 17.5 & $\mathbf{+1.9}$ & $-0.2$ & $\mathbf{+1.5}$ \\
Lorenz & 5 & 227.9 & $-4.8$ & $-2.5$ & $-4.5$ \\
R\"ossler & 5 & 104.0 & $+27.5$ & $-6.1$ & $\mathbf{+78.4}$ \\
Lorenz-96 & 5 & 39.2 & $\mathbf{+15.2}$ & $\mathbf{+16.3}$ & $\mathbf{+16.1}$ \\
Mackey--Glass & 200 & 597.2 & $-2.5$ & $-2.4$ & $-1.6$ \\
\end{tabular}
\end{ruledtabular}
\end{table}

Tables~\ref{tab:A} and~\ref{tab:B} give all comparisons.
One can see that, in one-step error, low rank is better than every baseline on the logistic map (by $17$--$22\%$) and better than the dense and orthogonal reservoirs on Lorenz-96 (by $17$--$22\%$).
On the other hand, it is worse on Mackey--Glass than every baseline (by $37$--$72\%$), worse on Lorenz than the sparse and orthogonal reservoirs (by $8\%$) and on NARMA10 than the dense reservoir (by $7\%$), and indistinguishable on H\'enon, R\"ossler and the switching process.
In valid prediction time, low rank is better on Lorenz-96 than every baseline ($39$ against $23$--$24$ steps), better on H\'enon than the sparse and orthogonal reservoirs (by $1.5$--$1.9$ steps), and better on R\"ossler than the orthogonal reservoir ($104$ against $26$ steps), where the variance across random seeds is large; it is not significantly worse on any task.
On Mackey--Glass, $94$--$99\%$ of the closed-loop runs remain valid for the full $600$ steps, so the VPT does not distinguish the models.

The hypothesis on NARMA10 was only partly confirmed.
On NARMA10, low rank was worse than all $3$ full-rank baselines in the mean, but the difference was significant after the Holm correction only against the dense reservoir.

Note two features of the selected configurations.
First, under the one-step score, the selected rank is small ($r\le20$) wherever low rank is better or indistinguishable, except for the switching process ($r=100$), and it is the largest allowed ($r=200$) where low rank is worse.
Second, the selected spectral radius is the smallest in the grid ($0.4$) for $59$ of the $60$ recurrent models on the logistic, H\'enon, R\"ossler and Lorenz-96 tasks under the one-step score ($70$ of $120$ over all tasks).
This indicates that the optimum lies at or beyond the edge of the grid towards weaker recurrence, and a similar observation was reported in Ref.~\onlinecite{griffith2019forecasting}.

\section{Discussion}
\label{sec:why}

\subsection{A control without recurrence}

We also consider a control with $W=0$, selected and tested in the same way as the other models.
It has the lowest one-step error of all models on the logistic map ($1.33\times10^{-5}$) and, in closed-loop prediction, valid prediction times of $44.8$ steps on Lorenz-96 and $475$ steps on R\"ossler, higher than those of every recurrent model.
Its one-step error, however, is large on H\'enon (scalar observation of a two-dimensional map), Mackey--Glass and NARMA10 (NRMSE $0.27$, $0.15$ and $0.89$, respectively).
On the Lorenz system, its one-step error is $38$--$49\%$ above that of the models in Table~\ref{tab:A}, while its prediction time is comparable ($220$ steps against $228$--$233$ in Table~\ref{tab:B}).

It is known that a reservoir without recurrent connections can predict fully observed chaotic systems,\cite{griffith2019forecasting,pyle2021domain,storm2022constraints,parlitz2024learning,jaurigue2024chaotic,kawano2026optimizing} although the optimal amount of recurrence depends on the system and on the criterion.\cite{platt2022systematic,carroll2022optimizing,hurley2025reservoir}
The control suggests an explanation of the pattern in Tables~\ref{tab:A} and~\ref{tab:B}: low rank is better than full rank on the tasks on which the control without recurrence is as good or better.
The one exception is the small advantage in VPT on H\'enon ($1.5$--$1.9$ steps), on which the control fails.
Proposition~\ref{prop:mc} and Fig.~\ref{fig:mc} suggest that a small rank reduces memory, so that a low-rank reservoir with small $r$ is close to a reservoir without recurrence, while it keeps $N$ random features.

\begin{figure*}
\includegraphics[width=\textwidth]{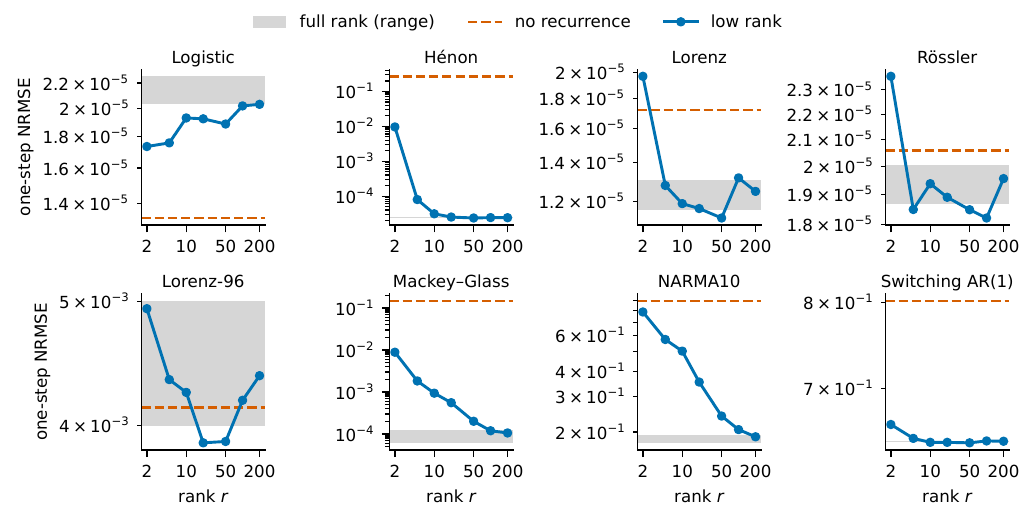}
\caption{One-step test NRMSE against rank; each point is the geometric mean over 30 random seeds at the configuration selected for that rank. Grey band: range of the 5 full-rank reservoirs (3 sparse, dense and orthogonal). Dashed: control without recurrence.}
\label{fig:rank}
\end{figure*}

Figure~\ref{fig:rank} shows the one-step test error for each rank, at the configuration selected for that rank.
On the tasks that require memory, the error decreases with $r$ over the whole grid on Mackey--Glass and NARMA10 (from $0.79$ at $r=2$ to $0.19$ at $r=200$ for NARMA10) and up to $r=50$ on H\'enon, and the error of the control without recurrence is much higher.
On the other tasks, the error depends only weakly on $r$ or is smallest at small $r$.
Note that ranks above $200$ were not tested, so this dependence on $r$ is established only for $r\le200$.

The number of random features also affects the error.
A dense reservoir with $N=20$ neurons has a recurrent matrix of rank at most $20$, as does a low-rank reservoir with $r=20$, but only $20$ features, and it is worse than that low-rank reservoir on every task: its one-step error is $0.52$ against $0.35$ on NARMA10, and larger by a factor of $4$ to $700$ on the deterministic tasks.
This indicates that a low-rank reservoir is not equivalent to a small reservoir, in agreement with Eq.~\eqref{eq:slave}.

\subsection{Partial observation and the lower bound on the rank}
\label{sec:dimension}

If a small rank reduces memory, low rank should be worse than full rank when only some coordinates of the system are observed.
In order to test this, we observed and predicted only the first coordinate of the Lorenz and R\"ossler flows, with ranks from $1$ to $200$, the full-rank baselines and the control without recurrence, with the procedure of Sec.~\ref{sec:protocol}.
We expected (i) large errors without recurrence and at $r=1$, and (ii) errors decreasing with $r$ towards the full-rank level; both expectations were confirmed.
For Lorenz, the one-step error falls from $0.11$ without recurrence to $6\times10^{-3}$ at $r=1$, $1.8\times10^{-4}$ at $r=5$ and $1.3\times10^{-5}$ at $r=200$, where full-rank reservoirs reach $1.0$--$1.2\times10^{-5}$, and the results for R\"ossler are similar.

\begin{figure*}
\includegraphics[width=0.9\textwidth]{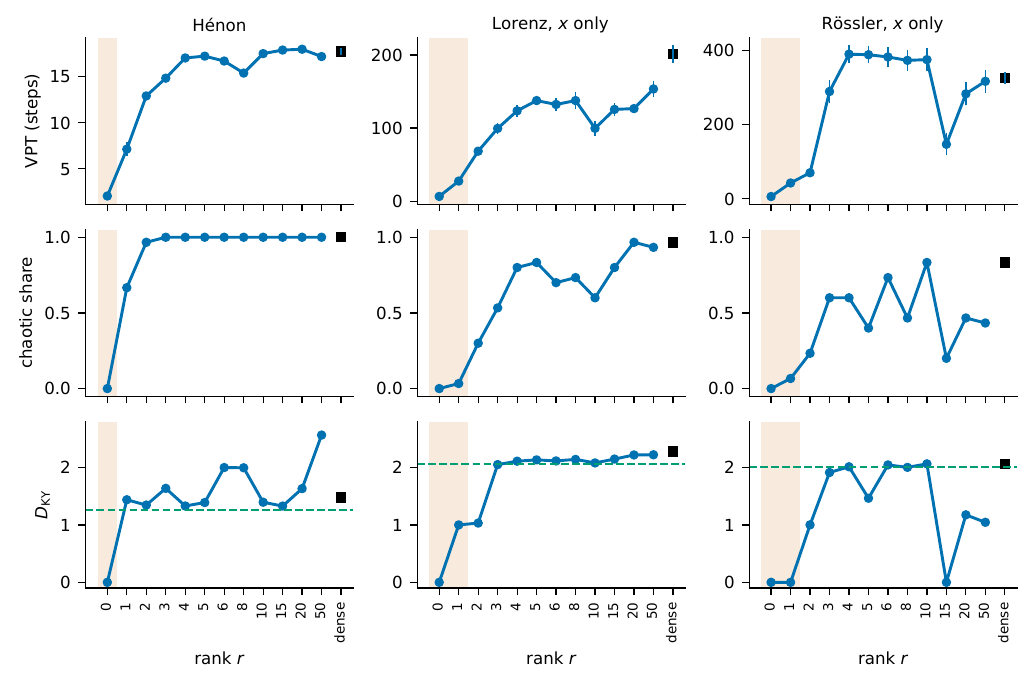}
\caption{Scalar observation, closed-loop prediction, 30 random seeds. Top: valid prediction time (mean and standard error). Middle: fraction of random seeds for which the closed loop is chaotic. Bottom: median Kaplan--Yorke dimension of the closed loop; dashed line: value for the true system. Shaded: ranks below the lower bound of Eq.~\eqref{eq:need}. Squares: dense reservoir.}
\label{fig:dim}
\end{figure*}

In a second experiment, we examined closed-loop prediction on a finer grid, $r\in\{0,1,2,3,4,5,6,8,10,15,20,50\}$, with a dense baseline and with configurations selected by the validation VPT.
We computed the largest Lyapunov exponents of the closed-loop map by the QR method along a closed-loop trajectory started from the last training state, the Kaplan--Yorke dimension from the $8$ largest exponents, and the fraction of random seeds for which the closed loop is chaotic, that is, its largest exponent exceeds $10\%$ of the true value.
Figure~\ref{fig:dim} shows the results, together with those for the H\'enon map.

Below the lower bound, the closed loop is never chaotic at $r=0$ in any of the 3 systems; it settles on a fixed point (output standard deviation below $10^{-6}$ for Lorenz and R\"ossler) or a non-chaotic orbit.
For the flows at $r=1$, the closed loop is chaotic for $3\%$ and $7\%$ of the random seeds, and the median dimension is $1.0$ and $0$, for Lorenz and R\"ossler, respectively.
This is consistent with Corollary~\ref{cor:dim}, according to which the closed loop cannot reproduce the attractor below the bound.

The lower bound is not sharp in these experiments.
At $r=2$, which satisfies Eq.~\eqref{eq:need} for the flows, the median dimension is still $1.0$, and the closed loop is chaotic for only $23$--$30\%$ of the random seeds.
The median Kaplan--Yorke dimension reaches about $2$ at $r=3$.
For H\'enon, the median largest exponent is $0.40$ at $r=1$ and within $1\%$ of the true value $0.419$ for $r\ge2$.
The Kaplan--Yorke dimension of the H\'enon closed loop, however, lies between $1.3$ and $2.6$ at all ranks $r\ge1$, above the true $1.26$, and is $1.48$ for the dense reservoir.
This suggests that the trained maps reproduce the expanding direction but contract more weakly than the target.

In order to examine whether the attractor dimension determines a sufficient rank, we tested a rule with a margin above the heuristic of Sec.~\ref{sec:theory}, $r+d=\lceil2D+1\rceil$, by analogy with the embedding dimension $2n+1$ in Takens' theorem\cite{takens1981detecting} (that is, $r=3$ for H\'enon and $r=5$ for the flows), with the following criteria: at least $90\%$ of the VPT of the dense reservoir and a largest exponent within $20\%$ of the true one for most random seeds.
The rule does not satisfy these criteria.
At $r=5$, the Lorenz VPT is $138$ steps against $201$ for the dense reservoir, and it remains at $154$ at $r=50$.
At $r=3$, the H\'enon VPT is $84\%$ of the dense value.
For R\"ossler, the VPT at $r=5$ exceeds the dense value ($388$ against $325$ steps), but the exponent criterion is not satisfied. That criterion was too strict for the R\"ossler system, since even the dense reservoir satisfies it for only a third of the random seeds.
We conclude that the rank needed for accurate closed-loop prediction is not determined by the attractor dimension alone.

With the leak rate fixed at $a=1$, the closed loop of the dense reservoir is chaotic for only $53$--$63\%$ of the random seeds for the two flows.
For H\'enon with $a=1$, the closed loop at $r=0$ is chaotic for $70\%$ of the random seeds, but its median Kaplan--Yorke dimension is $1.0$, consistent with Corollary~\ref{cor:dim}.
Since Corollary~\ref{cor:dim} holds for every leak rate, Fig.~\ref{fig:dim} shows the results with the leak rate selected from the grid; with $a=1$, the conclusions about the lower bound are the same.

\subsection{Orthogonal and cyclic latent matrices, and delay-based baselines}

By Propositions~\ref{prop:red} and~\ref{prop:mc}, the linear memory of a low-rank reservoir is governed by the $r\times r$ matrix $V\T U$.
As a demonstration, we replaced the Gaussian factors by $W=QAQ\T$ with $Q$ an $N\times r$ matrix with orthonormal columns and $A$ either a random orthogonal matrix or a cyclic shift, following orthogonal and cyclic reservoirs.\cite{white2004short,rodan2011minimum,gallicchio2024reservoir}
For a reservoir with the $\tanh$ activation and $r=50$, the estimated memory capacity (lags $0$--$400$) rises from $23$ with Gaussian factors to $48$--$50$ with orthogonal or cyclic $A$ at $\gamma=0.1$, close to the $55$ of a full orthogonal reservoir, and from $13$ to $26$ at $\gamma=0.5$, where the full orthogonal reservoir gives $22$.
These are estimates at a fixed input distribution and serve only to compare the constructions with each other (Sec.~\ref{sec:mc}).
At $r=200$, the test error on Mackey--Glass falls from $1.06\times10^{-4}$ to $4.7\times10^{-5}$ and on NARMA10 from $0.189$ to $0.167$, below the best full-rank reservoir on both ($6.2\times10^{-5}$ and $0.177$).
On the scalar-observation flows, however, the one-step error is $1.3$ to $4.3$ times higher than with Gaussian factors at every rank.

This construction would be useful as a method only if it were also better than delay-based models without recurrence on the memory tasks.
It is not (Table~\ref{tab:delay}).
A nonlinear vector autoregression on delayed inputs\cite{gauthier2021next,bollt2021explaining} has $4.3$ times lower error on Mackey--Glass and $1.85$ times lower on NARMA10, and random features of a delay vector are also better than the construction on Mackey--Glass.
We therefore present the construction only to illustrate Proposition~\ref{prop:red}, not as a method.
In closed-loop prediction, the order is reversed on the scalar Lorenz task: the recurrent models reach $182$--$206$ steps against $141$ and $118$ for the two delay models.

\begin{table*}
\caption{One-step test NRMSE (geometric mean, 30 random seeds) of the low-rank reservoir $W=QAQ\T$ ($r=200$, cyclic $A$) and of other models, each at its validation-selected configuration. ``Delay features'': $500$ random $\tanh$ features of a delay vector. NVAR: monomials up to degree two or three of a delay vector. Full rank (selected): the full-rank reservoir with the lowest validation error.}
\label{tab:delay}
\begin{ruledtabular}
\begin{tabular}{lcccc}
Model & Mackey--Glass & NARMA10 & Lorenz $x$ & R\"ossler $x$ \\
\hline
Low rank, $W=QAQ\T$ & $4.7\times10^{-5}$ & 0.167 & $1.8\times10^{-5}$ & $2.0\times10^{-5}$ \\
Low rank, Gaussian & $1.06\times10^{-4}$ & 0.189 & $1.3\times10^{-5}$ & $1.6\times10^{-5}$ \\
Full rank (selected) & $6.2\times10^{-5}$ & 0.180 & $9.8\times10^{-6}$ & $1.4\times10^{-5}$ \\
Cycle reservoir & $1.09\times10^{-4}$ & 0.190 & $1.1\times10^{-5}$ & $2.0\times10^{-5}$ \\
Delay features & $2.2\times10^{-5}$ & 0.191 & $6.0\times10^{-6}$ & $1.7\times10^{-5}$ \\
NVAR & $1.1\times10^{-5}$ & 0.090 & $9.5\times10^{-6}$ & $3.7\times10^{-6}$ \\
No recurrence & 0.146 & 0.891 & 0.108 & 0.116 \\
\end{tabular}
\end{ruledtabular}
\end{table*}

\section{Conclusion}
\label{sec:discussion}

In this work, we have studied echo state networks whose recurrent matrix is a fixed random matrix of low rank.
The recurrent dynamics of a low-rank reservoir reduce to $r$ latent variables, while the readout uses $N$ random features.
The rank bounds the linear memory, the number of non-trivial Lyapunov exponents and, in closed-loop prediction together with the output dimension, the dimension of the signals that the network can generate.
These statements hold for every $N$ and do not require the limit of large $N$.

The benchmark shows that low rank is neither generally better nor generally worse than full rank.
Its advantages appear on the tasks for which the control without recurrence is as good or better, and on these tasks a network without recurrence is a simpler alternative; the only exception is a small advantage in VPT on H\'enon.
Its disadvantages appear on Mackey--Glass and NARMA10, which require memory, and, slightly, on the Lorenz system.
On these 2 memory tasks, a nonlinear vector autoregression is better than every reservoir in one-step error.
In fact, there is no task in our set on which a random low-rank reservoir is significantly better than every other model we tested: its largest advantage, on Lorenz-96, is not significant against the sparse reservoir, and on that task the control without recurrence has the longest VPT.
Nevertheless, the family is useful for analysis: a single parameter, the rank, takes a reservoir from no recurrence ($r=0$) to a full-rank recurrent matrix ($r=N$), with a known upper bound on the linear memory capacity and on the dimension of the generated signals.

This work has several limitations.
All benchmark experiments use reservoirs with $N=500$ and simulated data.
In addition, many selected configurations lie on the edge of the grid (the smallest spectral radius and the smallest ridge parameter), so the comparisons are conditional on this grid.
The partial-observation and delay-baseline experiments cover only 3 and 4 tasks, respectively.
Last but not least, the Lyapunov diagnostics of Fig.~\ref{fig:dim} are computed from a single closed-loop trajectory of $2500$ steps for each random seed, which is short for the R\"ossler system, and Kaplan--Yorke dimensions are used as estimates of attractor dimension in Eq.~\eqref{eq:need}.

Some questions remain open.
The lower bound of Eq.~\eqref{eq:need} is not sufficient: for both flows, the median Kaplan--Yorke dimension reaches about $2$ only at $r=3$, one above the bound.
A sufficient condition on the rank is an open question.
A bound that uses the structure of $G$, in which only the last $d$ rows of $\tV\T$, those of $\Wout\T$, are trained, would be of interest.
So would a bound on the memory capacity of a reservoir with the $\tanh$ activation in terms of the rank. Our numerical results show that it is below that of full-rank reservoirs at the $3$ input scales tested, but we have no proof. For the activations considered by Ballarin, Grigoryeva and Ortega,\cite{ballarin2025nonlinear} the capacity of a low-rank network is $1$ at large and $r+1$ at small input scale (Sec.~\ref{sec:mc}). Whether $r+1$ bounds it at every scale, and for $\tanh$, is left for further study. Another open question is whether low rank changes the total information processing capacity or only moves it from linear memory to nonlinear functions of the latent state.

\begin{acknowledgments}
This research was supported by Hana Financial Group. AI-based tools were used to assist with the code for the numerical experiments and the figures, and with the preparation of the manuscript. The authors reviewed all results and take full responsibility for the content.
\end{acknowledgments}

\section*{Author declarations}
\subsection*{Conflict of interest}
The authors have no conflicts to disclose.

\section*{Data availability}
The data that support the findings of this study are openly available in GitHub at \url{https://github.com/jongha-jeon-dev/lowrank-esn}. The repository contains the code that generates every time series from fixed seeds, the per-seed result files, and the scripts that produce the tables and figures. No external or proprietary data were used.

\appendix

\section{Proof of Proposition~\ref{prop:lyap}(ii)}
\label{app:lyap}

We use the notation of Sec.~\ref{sec:lyap}.
Let $\delta_t=\Phi_t\delta_0$, $\zeta_t=V\T\delta_t=\Psi_t\zeta_0$ and $B_k=D_kU$, so that $\|B_k\|\le\|U\|$ and
\begin{equation}
\delta_t=(1-a)^t\delta_0+a\sum_{k<t}(1-a)^{t-1-k}B_k\Psi_k\zeta_0 .
\label{eq:var}
\end{equation}
Write $\mu=\lambda_\Psi(\zeta_0)$, and let $G(\lambda)$ and $F(\lambda)$ be the subspaces of vectors with exponent at most $\lambda$ for $\Phi$ and $\Psi$.
We show $\dim G(\lambda)=\dim F(\lambda)+(N-r)\mathbf 1[\lambda\ge-\kappa]$.

\emph{Step 1.} $\|\delta_t\|\ge\|\zeta_t\|/\|V\|$, so $\lambda_\Phi(\delta_0)\ge\mu$.

\emph{Step 2.} For every $\varepsilon>0$, $\|\Psi_k\zeta_0\|\le C_\varepsilon e^{(\mu+\varepsilon)k}$, and Eq.~\eqref{eq:var} gives $\|\delta_t\|\le C't\,e^{\max(-\kappa,\mu+\varepsilon)t}$. Hence $\lambda_\Phi(\delta_0)\le\max(\mu,-\kappa)$, and $\lambda_\Phi(\delta_0)=-\kappa$ if $\zeta_0=0$, $\delta_0\ne0$.

\emph{Step 3: $\lambda\ge-\kappa$.} By Steps 1 and 2, $G(\lambda)=(V\T)^{-1}F(\lambda)$, of dimension $N-r+\dim F(\lambda)$.

\emph{Step 4: $\lambda<-\kappa$, $a<1$.}
On $\{\zeta_0:\lambda_\Psi(\zeta_0)<-\kappa\}$ the series
$L\zeta_0=-a\sum_{k\ge0}(1-a)^{-1-k}B_k\Psi_k\zeta_0$
converges absolutely and is linear.
Since $aV\T B_k=A_k-(1-a)I_r$, it telescopes: $V\T L\zeta_0=\zeta_0-\lim_n(1-a)^{-n}\Psi_n\zeta_0=\zeta_0$, so $L$ is injective.
For $\delta_0=L\zeta_0$, Eq.~\eqref{eq:var} becomes $\delta_t=-a\sum_{k\ge t}(1-a)^{t-1-k}B_k\Psi_k\zeta_0$, whence $\|\delta_t\|\le C''e^{(\mu+\varepsilon)t}$ and, with Step 1, $\lambda_\Phi(L\zeta_0)=\mu$.
If $\delta_0\in G(\lambda)$, then $\zeta_0\in F(\lambda)$ by Step 1, and $\delta_0-L\zeta_0\in K$ has exponent below $-\kappa$; non-zero vectors of $K$ have exponent exactly $-\kappa$, so $\delta_0=L\zeta_0$.
Thus $G(\lambda)=L(F(\lambda))$ and $\dim G(\lambda)=\dim F(\lambda)$.

\emph{Step 5: $a=1$.} Then $\delta_{t+1}=B_t\Psi_t\zeta_0$ and $\|\Psi_{t+1}\zeta_0\|/\|V\|\le\|\delta_{t+1}\|\le\|U\|\|\Psi_t\zeta_0\|$, so $G(\lambda)=(V\T)^{-1}F(\lambda)$ for every $\lambda>-\infty$. \qed

Part (iii) follows from the block-triangular form of $M_t$ in a basis adapted to $K$.

\section{Numerical details}
\label{app:details}

For the one-step NRMSE, a leak rate of $a=1$ was selected for $102$ of the $128$ model--task pairs ($16$ models, namely $15$ reservoirs and the control without recurrence, on $8$ tasks), and the smallest ridge parameter, $10^{-10}$, for $107$ of them.
For the VPT, $a=0.3$ was selected for $49$ of the $96$ model--task pairs ($16$ models on $6$ tasks).

The Lorenz, R\"ossler and Lorenz-96 systems are integrated with the classical fourth-order Runge--Kutta method, using $2$, $5$ and $5$ steps per sampling interval, respectively.
The Mackey--Glass equation is integrated with the same method and a step size of $0.1$, with the delayed term linearly interpolated at the half steps.
In each case, the first $2000$ samples are discarded as a transient.
For $2$ of the $30$ test realisations, the NARMA10 recursion diverges; for these, the input sequence is resampled from an independent random stream derived from the same seed, so that the other realisations are unaffected.
The readout is fitted by ridge regression with an unpenalised intercept, and the validation VPT is averaged over $5$ evenly spaced starting points in the validation set.

Table~\ref{tab:time} reports the wall-clock time of a single state update, measured for our NumPy/SciPy implementation on a laptop with an Intel Core i5-1340P processor.
The low-rank update is faster than the dense one at every network size, and faster or slower than the sparse one depending on the rank and the density, in agreement with the operation counts of Sec.~\ref{sec:cost}.

\begin{table}
\caption{Wall-clock time of a single reservoir state update in microseconds (best of 5 repetitions).}
\label{tab:time}
\begin{ruledtabular}
\begin{tabular}{lccc}
Structure & $N=500$ & $N=2000$ & $N=8000$ \\
\hline
Low rank, $r=5$ & 19 & 57 & 164 \\
Low rank, $r=20$ & 25 & 75 & 205 \\
Low rank, $r=200$ & 59 & 248 & 1690 \\
Sparse, density $0.01$ & 22 & 85 & 753 \\
Sparse, density $0.05$ & 29 & 174 & 4964 \\
Dense & 62 & 1302 & 34467 \\
\end{tabular}
\end{ruledtabular}
\end{table}

\bibliography{refs}

\end{document}